\documentclass[runningheads]{llncs}
\usepackage[T1]{fontenc}
\usepackage{newtxtext}
\usepackage[varvw]{newtxmath}
\usepackage{graphicx}
\usepackage{amsmath}

\begin{document}

\title{WithinGRPO: Adaptive Within-View Policy Optimization for Medical Image Segmentation}
\titlerunning{WithinGRPO}

\author{Kyungkeon Chung \and
Hyejin Lee \and
Junyoung Park}

\authorrunning{K. Chung et al.}

\institute{UX Factory, Inc., Seongnam-si, South Korea\\
\email{\{kunnyjung,hyejin,junyoung\}@uxf.ai}}

\maketitle

\begin{abstract}
Group Relative Policy Optimization (GRPO) learns from
differences in the quality of multiple outputs sampled
from the same input. In medical image segmentation,
however, masks sampled from a single probability map
can differ at the pixel level yet receive nearly
identical rewards, limiting the relative learning signal.
We propose WithinGRPO, a policy optimization framework
that operates on a single segmentation head without
modifying the model architecture or increasing inference
cost.
We sample candidate masks from multiple rotated views
of each image to capture reward variations that may
remain undetected in a single orientation.
Pooling these candidates into one group, however,
can distort their relative evaluation because prediction
quality varies across views.
We therefore compute advantages independently within
each view.
We further observe that groups with smaller reward
dispersion yield less consistent policy gradient
directions across independent sampling trials.
Based on this observation, we adaptively downweight
their contribution to policy optimization.
We found that grouping candidates within each view
reduced the variance of policy gradient estimates
and improved their directional consistency across
independent sampling trials.
Across seven segmentation architectures, WithinGRPO
improved mean Dice over standard supervised training
by 0.81 and 0.94 percentage points on ACDC and
ISIC 2018, respectively.
Our findings suggest that even under a fixed sampling
budget, the choice of which candidates to compare
and how much to trust their relative rewards can
determine the effectiveness of policy optimization
in dense prediction.

\end{abstract}

\section{Introduction}
\label{sec:intro}

Accurate medical image segmentation plays a crucial role in disease diagnosis, treatment planning, and clinical decision-making~\cite{review}. A wide range of network architectures and training strategies have been explored to improve segmentation accuracy~\cite{nnunet,med,bat,unet,unext}. Of particular practical interest is improving segmentation performance through training alone, without modifying the model architecture or increasing inference cost.

Group Relative Policy Optimization (GRPO) has recently gained attention in the training of large language models (LLMs)~\cite{r1,grpo}. It optimizes a model using relative rewards among multiple outputs sampled from the same input~\cite{grpo}. However, obtaining informative rollouts for medical image segmentation presents a particular challenge. Repeated sampling from a single prediction map may produce masks that differ at the pixel level yet exhibit little variation in segmentation quality, limiting the relative learning signal. To generate diverse segmentation candidates, S-GRPO employs a multi-head architecture~\cite{sgrpo}. This raises a fundamental question: Can we obtain informative rollouts and reliably perform policy optimization using a single segmentation head while preserving the original model architecture and inference cost? To answer this question, we propose \textbf{WithinGRPO},
a training framework built on three components:
multi-view sampling, within-view grouping, and
adaptive weighting.

\begin{figure}[htbp]
\centering
\includegraphics[width=\linewidth]{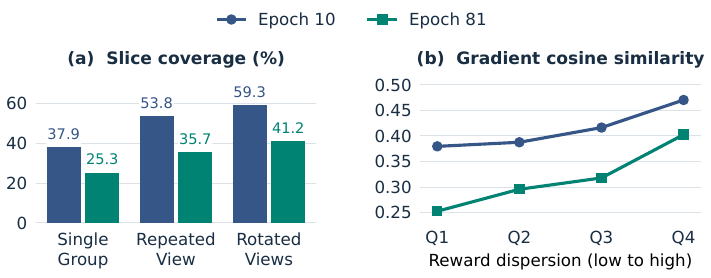}
\caption{ACDC results using a supervised ResNet-18 U-Net.
(a) Percentage of validation slices with at least one
group whose Dice reward standard deviation exceeds
0.3 percentage points. We compare $1\times64$ and
$4\times16$ masks at the original orientation against
$4\times16$ masks across four rotations.
(b) Median gradient cosine similarity across reward
dispersion quartiles, estimated from 64 independent
draws of 16 masks per view without standard deviation
normalization or adaptive weighting. 
Quartiles are determined using a separate
draw of 16 masks per view.}
\label{fig:views_reliability}
\end{figure}

The first challenge is to obtain meaningful relative learning signals. Repeatedly sampling masks from a single probability map does not guarantee sufficient reward dispersion. To address this, we propose \textbf{Multi-view Sampling}, which rotates each image in $90^\circ$ increments and independently samples masks from the predictive distribution of each view. As shown in Fig.~\ref{fig:views_reliability}(a), under a fixed sampling budget, using multiple views increases the likelihood of obtaining at least one group with sufficient reward dispersion.

However, the conditional distribution over segmentation masks can vary across orientations of the same image~\cite{rot}. Pooling candidates from different views into a single group causes the resulting advantages to reflect both the relative quality of individual candidates and differences in prediction difficulty across views. We empirically found that such pooling increases the variance of policy gradient estimates and reduces their directional consistency. We therefore propose \textbf{Within-view GRPO}, which computes advantages independently within each view.

Standard GRPO normalizes advantages by the standard deviation of rewards within each group, potentially amplifying even marginal reward differences~\cite{drgrpo,grpo}. As shown in Fig.~\ref{fig:views_reliability}(b), we observed that independent policy gradient estimates tend to exhibit lower directional consistency in groups with smaller reward dispersion. Motivated by this observation, we propose \textbf{Adaptive Weighting}. We preserve the magnitude of relative reward differences by omitting standard deviation normalization and further downweight the contribution of groups with low reward dispersion to the policy gradient.

Our main contributions are summarized as follows.

\begin{itemize}
    \item \textbf{WithinGRPO.}
    We propose a method that combines rotation-based multi-view sampling with within-view relative policy optimization without modifying the underlying segmentation architecture.

    \item \textbf{Adaptive Policy Optimization.}
    We investigate the relationship between reward dispersion and the directional consistency of policy gradient estimates and use this relationship to adaptively adjust the contribution of each group to training.

    \item \textbf{Empirical and Gradient Analysis.}
    We demonstrate that grouping candidates by view reduces the variance of policy gradient estimates and improves their directional consistency. Across seven segmentation models, our method improves mean Dice scores over standard supervised training by 0.81 and 0.94 percentage points on ACDC and ISIC~2018, respectively, with no additional inference cost.
\end{itemize}

\section{Method}
\label{sec:method}

\begin{figure}[htbp]
\centering
\includegraphics[width=\linewidth]{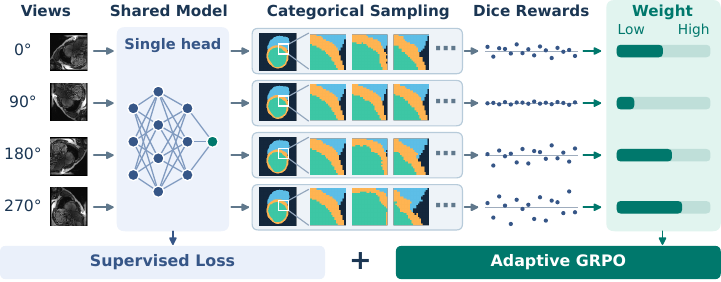}
\caption{Overview of WithinGRPO on an ACDC slice. Each row represents one rotation. Dots show Dice rewards relative to the view mean. Within each view, the same 16 masks determine both the advantages and the policy weight. Masks, rewards, and weights are schematic.}
\label{fig:framework}
\end{figure}

\noindent\textbf{Multi-View Rollout Generation.}
We apply the same single-head segmentation model to four rotations of each training image $x$ ($0^\circ$, $90^\circ$, $180^\circ$, and $270^\circ$). We rotate the logits back to the original orientation before applying softmax so that all views share the same reference mask (Fig.~\ref{fig:framework}).

For each view $v$, we independently draw a class label at every pixel from its categorical distribution. Repeating this $G=16$ times per view yields 64 masks from four probability maps. We score each mask $m_{vi}$ by its mean hard Dice~\cite{dice} over foreground classes present in the prediction or the reference. If the reference contains only background, we use background Dice.

\noindent\textbf{Within-View GRPO.}
Let $r_{vi}$ denote the reward of mask $m_{vi}$, $\bar r_v$ the mean reward in view $v$, and $\bar r$ the global mean. Centering each reward at the global mean gives
\begin{equation}
    r_{vi}-\bar r
    = \underbrace{r_{vi}-\bar r_v}_{\text{within-view deviation}}
    + \underbrace{\bar r_v-\bar r}_{\text{view offset}}.
    \label{eq:view_offset}
\end{equation}
The offset can give a mask a negative advantage even when its reward exceeds the mean for its own view.

To remove this offset, we use the mean reward of the other $G-1$ masks in the same view as a leave-one-out baseline~\cite{rloo}. The advantage and policy loss are
\begin{equation}
    A_{vi} = \frac{G}{G-1}(r_{vi}-\bar r_v),
    \qquad
    \mathcal{L}_{\mathrm{PG}}^{v}
    = -\frac{1}{G}\sum_{i=1}^{G} A_{vi}\log\pi_\theta(m_{vi}\mid x,v).
    \label{eq:view_advantage}
\end{equation}
We compute $\log\pi_\theta(m_{vi}\mid x,v)$ by summing the log probabilities of the sampled labels over all pixels. We take one on-policy step per batch of rollouts~\cite{reinforce}, treating the masks and rewards as constants.

\noindent\textbf{Adaptive Weighting and Training Objective.}
We omit standard deviation normalization~\cite{drgrpo}
to preserve the magnitude of reward differences.
However, even without normalization, views with low
reward dispersion exhibit less consistent policy
gradient directions across independent samples
(Fig.~\ref{fig:views_reliability}(b)).
Motivated by this observation, we further attenuate
the policy contributions of these views using
the same $G$ rewards to compute
\begin{equation}
    \sigma_v^2 = \frac{1}{G-1}
    \sum_{i=1}^{G}(r_{vi}-\bar r_v)^2,
    \qquad
    \beta_v = \frac{\sigma_v}{\sigma_v+c}.
    \label{eq:view_weight}
\end{equation}
We calibrate $c$ once per dataset using the median
positive $\sigma_v$ across training views at
initialization and keep it fixed across architectures
($8.91\times10^{-4}$ for ACDC and
$1.93\times10^{-3}$ for ISIC 2018).
For $\sigma_v\ll c$, the standard deviation of the
weighted advantages $\beta_v A_{vi}$ scales
quadratically with $\sigma_v$, while for
$\sigma_v\gg c$, $\beta_v$ approaches one,
preserving the original policy contribution.

We sum cross-entropy and soft Dice losses~\cite{vnet}
to obtain $\mathcal{L}_{\mathrm{sup}}^v$ for each view.
Averaging over the four views gives the per-image
objective
\begin{equation}
    \mathcal{L}(\theta)
    = \frac{1}{4}\sum_{v=1}^{4}
    \left(\mathcal{L}_{\mathrm{sup}}^v
    +\beta_v\mathcal{L}_{\mathrm{PG}}^v\right).
    \label{eq:training_objective}
\end{equation}
We hold $\beta_v$ fixed during backpropagation.
A view with identical rewards still contributes
its full supervised loss.
At inference, we run the model once on the original
image and take the pixelwise argmax.

\section{Results and Discussion}
\label{sec:results}

\subsection{Experimental Setup}
\label{sec:setup}

\noindent\textbf{Datasets.}
We evaluated our method on ACDC~\cite{acdc} and ISIC 2018~\cite{isic2018}, covering multi-class cardiac MRI segmentation and binary skin lesion segmentation, respectively. 
For ACDC, we used a patient-level split of 69/10/20 for training, validation, and testing. 
For ISIC 2018, we retained 2,522/64/1,000 images after filtering duplicates and identified cross-split overlaps. 
All images were resized to $224\times224$.

\noindent\textbf{Implementation Details.}
We evaluated seven segmentation architectures using AdamW with a batch size of 8 and cosine learning rate decay~\cite{sgdr,adam}. 
Our method uses four views at $90^\circ$ intervals and samples 16 masks per view.
For each architecture, we selected the checkpoint with the highest validation Dice within the first 100 epochs.
We report Dice, IoU, and Boundary IoU~\cite{boundaryiou}, using a boundary width of 2\% of the image diagonal. For ACDC, we extracted boundaries slice-wise and
aggregated intersection and union counts per volume
and class.
All evaluations used single-view deterministic inference.

\subsection{Main Results}
\label{sec:main}

\begin{table}[t]
\caption{Test scores (\%) on ACDC and ISIC 2018. Architectures are ranked by mean Dice gain across the two datasets. Boundary IoU (BIoU) uses a six-pixel inner band. Bold indicates the higher score in each pair.}
\label{tab:seg4}
\centering\footnotesize
\setlength{\tabcolsep}{1pt}\renewcommand{\arraystretch}{1.1}
\begin{tabular*}{\linewidth}{@{\extracolsep{\fill}}llrrrrrr@{}}\hline
& & \multicolumn{3}{c}{ACDC} & \multicolumn{3}{c}{ISIC 2018} \\
\cline{3-5}\cline{6-8}
Architecture & Training & Dice$\uparrow$ & IoU$\uparrow$ & BIoU$\uparrow$ & Dice$\uparrow$ & IoU$\uparrow$ & BIoU$\uparrow$ \\\hline
UNeXt~\cite{unext} & Baseline & 87.08 & 78.25 & 73.98 & 85.56 & 77.61 & 33.38 \\
 & WithinGRPO & \textbf{89.13} & \textbf{81.20} & \textbf{77.36} & \textbf{87.28} & \textbf{80.18} & \textbf{42.03} \\
\noalign{\vskip 2pt}
LEDNet~\cite{led} & Baseline & 88.05 & 79.43 & 74.92 & 85.35 & 76.97 & 31.29 \\
 & WithinGRPO & \textbf{89.87} & \textbf{82.13} & \textbf{77.94} & \textbf{86.82} & \textbf{79.14} & \textbf{36.53} \\
\noalign{\vskip 2pt}
DeepLabV3~\cite{deep} & Baseline & 84.13 & 73.39 & 67.03 & 88.38 & 80.78 & 34.94 \\
 & WithinGRPO & \textbf{84.47} & \textbf{73.85} & \textbf{67.44} & \textbf{89.94} & \textbf{83.13} & \textbf{41.35} \\
\noalign{\vskip 2pt}
DABNet~\cite{dab} & Baseline & 89.33 & 81.43 & 77.35 & 84.78 & 75.88 & 28.05 \\
 & WithinGRPO & \textbf{89.71} & \textbf{81.99} & \textbf{78.09} & \textbf{85.71} & \textbf{76.97} & \textbf{30.09} \\
\noalign{\vskip 2pt}
U-Net (R18)~\cite{resnet,unet} & Baseline & 90.95 & 83.91 & 80.36 & 89.20 & 82.16 & 39.72 \\
 & WithinGRPO & \textbf{91.39} & \textbf{84.61} & \textbf{80.97} & \textbf{89.99} & \textbf{83.32} & \textbf{42.26} \\
\noalign{\vskip 2pt}
SegFormer-B1~\cite{seg} & Baseline & 90.87 & 83.77 & 79.96 & 88.70 & 81.28 & 36.79 \\
 & WithinGRPO & \textbf{91.32} & \textbf{84.46} & \textbf{80.75} & \textbf{89.09} & \textbf{81.72} & \textbf{37.14} \\
\noalign{\vskip 2pt}
BATFormer~\cite{bat} & Baseline & 90.81 & 83.69 & 80.22 & \textbf{86.01} & \textbf{78.20} & \textbf{34.62} \\
 & WithinGRPO & \textbf{90.96} & \textbf{83.98} & \textbf{80.49} & 85.74 & 77.26 & 30.12 \\
\hline
Mean & Baseline & 88.74 & 80.55 & 76.26 & 86.86 & 78.98 & 34.11 \\
 & WithinGRPO & \textbf{89.55} & \textbf{81.74} & \textbf{77.58} & \textbf{87.79} & \textbf{80.25} & \textbf{37.07} \\
\hline
\end{tabular*}
\end{table}

As shown in Table~\ref{tab:seg4}, WithinGRPO improves
all three metrics in 13 of the 14 architecture--dataset
combinations.
Across seven architectures, our method improves the mean Dice
score by 0.81 and 0.94 percentage points on ACDC and ISIC 2018,
respectively. Mean Boundary IoU also increases by 1.32 and
2.96 percentage points, respectively.
These improvements are achieved without modifying the network
architecture or introducing additional inference costs.

Interestingly, architectures with lower inference FLOPs
tended to benefit more from our method.
Across the seven architectures, inference FLOPs were
negatively correlated with Dice gains averaged over both
datasets (Spearman's $\rho=-0.857$, $p=0.024$).
This observation suggests that training-time policy
optimization may improve medical image segmentation
under limited inference budgets without introducing
additional inference costs.

\subsection{Further Analysis}
\label{sec:ablation}

\begin{table}[t]
\caption{Component ablation on ACDC. Mean (7) covers all seven
models in Table~\ref{tab:seg4}. Batch mean assigns the same
step's mean adaptive weight to every view.}
\label{tab:ablation}
\centering\footnotesize
\setlength{\tabcolsep}{1pt}
\renewcommand{\arraystretch}{1.1}
\begin{tabular*}{\linewidth}{@{\extracolsep{\fill}}cllrrrr@{}}
\hline
\multicolumn{3}{c}{Training configuration} &
\multicolumn{4}{c}{Test Dice (\%)$\uparrow$} \\
\cline{1-3}\cline{4-7}
Rotation & GRPO group & Weight & UNeXt & U-Net & SegFormer-B1 & Mean (7) \\
\hline
-- & -- & -- & 87.08 & 90.95 & 90.87 & 88.74 \\
$\checkmark$ & -- & -- & 88.51 & 90.98 & 91.07 & 89.03 \\
$\checkmark$ & Global & 1 & 87.31 & 89.36 & 90.47 & 87.25 \\
$\checkmark$ & Within-view & 1 & 88.65 & 90.18 & 90.93 & 89.34 \\
$\checkmark$ & Within-view & Batch mean & 88.43 & 90.88 & 90.93 & 89.26 \\
\hline
$\checkmark$ & Within-view & \textbf{Adaptive (ours)}
& \textbf{89.13} & \textbf{91.39} & \textbf{91.32} & \textbf{89.55} \\
\hline
\end{tabular*}
\end{table}

\noindent\textbf{Component Ablation.}
As shown in Table~\ref{tab:ablation}, rotation augmentation
alone accounts for only part of the observed improvement.
Pooling all 64 rollouts into a single GRPO group reduces
mean Dice from 89.03\% to 87.25\%.
In contrast, dividing the 64 rollouts into four groups
of 16 according to rotation improves mean Dice to 89.34\%.
These results suggest that increasing rollout diversity
alone is insufficient, and that how rollouts are grouped
for relative reward estimation is equally important.
Furthermore, adaptive weighting outperforms both uniform
and batch-mean weighting, suggesting that allocating
policy gradients according to each group's reward dispersion
is more effective than simply adjusting their overall magnitude.
Combining all three components achieves the highest mean
Dice of 89.55\% across seven architectures.

\begin{figure}[t]
\centering
\includegraphics[width=\linewidth]{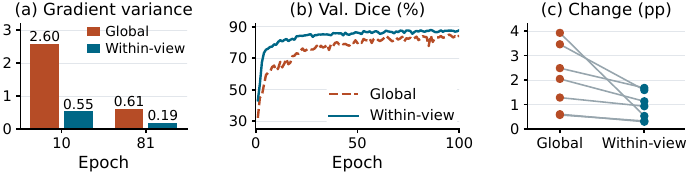}
\caption{Global and within-view grouping on ACDC. (a) Median policy gradient variance across 256 training slices at two U-Net checkpoints from Fig.~1. For each slice, we repeated sampling 64 times. Each draw used the same masks for both schemes, pooled across rotations (Global) or grouped by rotation (Within-view). (b) Mean validation Dice across seven backbones. (c) Mean absolute change in validation Dice between consecutive epochs from 51 to 100, in percentage points. Each line connects one backbone's results.}
\label{fig:grouping}
\end{figure}

\noindent\textbf{Effect of Within-view Grouping.}
To isolate the effect of grouping, we fixed all policy
weights to one for both global and within-view GRPO.
As shown in Fig.~\ref{fig:grouping}(a), within-view
grouping reduces the median policy gradient variance
from 2.60 to 0.55 at epoch 10 and from 0.61 to 0.19
at epoch 81.
This reduction is observed in 97.3\% and 96.5\%
of the evaluated slices, respectively.
The corresponding median signal-to-noise ratios (SNR)
increase from 0.50 to 1.26 and from 0.47 to 0.82,
indicating that the variance reduction reflects more
reliable gradient estimation beyond a reduction in
gradient magnitude. 
The median pairwise cosine similarity between
independent policy gradient estimates also increases
from 0.18 to 0.63 at epoch 10 and from 0.18 to
0.41 at epoch 81.

This improvement in gradient reliability is accompanied
by faster early learning across all seven architectures,
with a 14.37 percentage point increase in mean validation
Dice over the first 20 epochs (Fig.~\ref{fig:grouping}(b)).
During epochs 51--100, within-view grouping also reduces
epoch-to-epoch fluctuations in validation Dice by 54.9\%
on average, with consistent reductions across all seven
architectures (Fig.~\ref{fig:grouping}(c)).
These results suggest that accounting for view-specific
reward distributions benefits both early learning and
late-stage training stability.

\begin{table}[t]
\caption{Gradient component ablation on ACDC
using ResNet-18 U-Net. All variants use four
rotated views.}
\label{tab:grad_components}
\centering\footnotesize
\setlength{\tabcolsep}{2pt}\renewcommand{\arraystretch}{1.1}
\begin{tabular*}{\linewidth}{@{\extracolsep{\fill}}llrr@{}}\hline
Supervised loss & Policy gradient component & Test Dice (\%)$\uparrow$ & Test IoU (\%)$\uparrow$ \\\hline
CE + Dice & None & 90.98 & 83.97 \\
CE + 2$\times$ Dice & None & 90.78 & 83.68 \\
\hline
CE + Dice & Parallel only & 90.64 & 83.36 \\
CE + Dice & Orthogonal only & 91.01 & 83.97 \\
CE + Dice & Parallel + random noise & 90.77 & 83.64 \\
\hline
CE + Dice & \textbf{Full (WithinGRPO)} & \textbf{91.39} & \textbf{84.61} \\
\hline
\end{tabular*}
\end{table}

\noindent\textbf{Gradient Component Analysis.}
For ResNet18 U-Net trained on ACDC, we observed a
median cosine similarity of 0.73 between the policy
and Soft Dice gradients at epoch 81 under the same
sampling configuration used during training.
This alignment raises a question: does policy
optimization simply reinforce the Soft Dice gradient?

To investigate this question, we decompose the policy
gradient $g_{\mathrm{P}}$ into components parallel and
orthogonal to the soft Dice gradient $g_{\mathrm{D}}$:
\begin{equation}
g_{\parallel} =
\frac{\langle g_{\mathrm{P}},g_{\mathrm{D}}\rangle}
{\|g_{\mathrm{D}}\|_2^2}g_{\mathrm{D}},
\qquad
g_{\perp} = g_{\mathrm{P}}-g_{\parallel}.
\end{equation}

We evaluate these components using ResNet18 U-Net on
ACDC (Table~\ref{tab:grad_components}).
Neither doubling the soft Dice coefficient nor retaining
only $g_{\parallel}$ improves upon the supervised baseline,
suggesting that simply reinforcing Dice supervision is
insufficient to explain the observed gain.
Retaining only $g_{\perp}$ yields a marginal improvement.
To examine whether this component acts merely as stochastic
regularization, we replace it with norm-matched random
noise orthogonal to $g_{\mathrm{D}}$, while preserving
$g_{\parallel}$.
This substitution reduces Dice from 91.39\% to 90.77\%,
suggesting that the direction of the residual may carry
useful information.
The full policy gradient achieves the highest performance,
supporting a complementary role for the two components
in this setting. 

\section{Conclusion}

We presented WithinGRPO, a policy optimization framework
for medical image segmentation that preserves the original
model architecture and inference cost.
Our findings highlight the importance of how candidate
masks are generated, compared, and weighted.
Under a fixed sampling budget, multiple rotated views
exposed reward variations that repeated sampling from
a single view could overlook.
Grouping candidates within each view reduced policy
gradient variance and improved directional consistency.
Furthermore, downweighting groups with less reproducible
gradient directions improved average performance over
both uniform and batch-mean weighting.
Our gradient component analysis on ResNet-18 U-Net
also suggests that neither stronger Dice supervision
nor stochastic perturbations alone fully explain
the observed improvement.
Across seven architectures, WithinGRPO improved mean
Dice by 0.81 and 0.94 percentage points on ACDC and
ISIC 2018, respectively.
These findings suggest that the effectiveness of policy
optimization in dense prediction depends on both the
availability and reliability of relative learning signals.

\bibliographystyle{splncs04}
\bibliography{references}

\end{document}